\documentclass[11pt]{article}

\usepackage[preprint]{acl}

\usepackage{times}
\usepackage{latexsym}
\usepackage[T1]{fontenc}
\usepackage[utf8]{inputenc}
\usepackage{microtype}
\usepackage{inconsolata}
\usepackage{graphicx}

\usepackage{booktabs}
\usepackage{multirow}
\usepackage{xcolor}
\usepackage{colortbl}
\usepackage{amsmath}
\usepackage{amssymb}
\usepackage{pgfplots}
\pgfplotsset{compat=1.18}

\newcommand{\ours}{FlipBack}

\newif\ifdraft\drafttrue

\newcommand{\up}{\textsuperscript{$\uparrow$}}

\newcommand{\best}[1]{\textbf{#1}}
\newcommand{\second}[1]{\underline{#1}}
\newcommand{\cmark}{\checkmark}
\newcommand{\xmark}{$\times$}
\newcommand{\na}{--}

\definecolor{rankA}{RGB}{189,215,238}
\definecolor{rankB}{RGB}{222,235,247}
\newcommand{\rkA}[1]{\cellcolor{rankA}#1}
\newcommand{\rkB}[1]{\cellcolor{rankB}#1}

\title{FlipBack: Self-Cued Back-and-Forth Reading for \\ Long-Context Understanding}

\author{Heng Wang\textsuperscript{1} \ \ \ \ \ \ \ \ Kartik Balasubramaniam\textsuperscript{2} \ \ \ \ \ Sambit Sahu\textsuperscript{2} \ \ \ \ \ \
\\ \textbf{William M. Campbell\textsuperscript{2}} \ \ \ \ \
\textbf{Yue Wu\textsuperscript{2}} \ \ \ \ \
\textbf{Jiawei Han\textsuperscript{1}} \ \ \ \ \ \ \textbf{Heng Ji\textsuperscript{1}} \\
\textsuperscript{1}University of Illinois Urbana-Champaign \ \ \textsuperscript{2}Capital One \\
\texttt{\{heng6, hanj, hengji\}@illinois.edu} \\
}

\begin{document}
\maketitle
\begin{abstract}
Large language models (LLMs) lose accuracy as their input grows, largely because they fail to locate the few passages holding the evidence, which the question rarely points to.
Skilled readers instead read back and forth: they work out what they still need and flip back to reread it.
We show that LLMs can do the same. When a Qwen3 model states in a short line what it still needs, the attention of its retrieval heads while it writes that line finds the evidence about twice as often as its attention from the question. We propose \ours{}, a training-free method in which the model repeatedly states what it still needs and rereads verbatim the passages its attention links to it. On six long-context benchmarks, \ours{} raises average accuracy of Qwen3-4B and Qwen3-8B by 40\% and 43\% over the vanilla model and by more than 12 points over the strongest training-free baseline, at 1.67$\times$ the model time of direct answering. It also helps Gemma 4 12B with self-selected heads.
Ablations show that the gains come from rereading the passages the statement points to, guided by the model's evolving need. The gains hold at every context length up to 128K tokens.

\end{abstract}

\section{Introduction}\label{sec:intro}

Recent large language models (LLMs) accept contexts of 128K tokens and more, but their accuracy still falls as the input grows, even when the answer is in the context \citep{liu-etal-2024-lost,yen2025helmet}.
Understanding a long input requires finding the few passages that matter among thousands that do not, and the question rarely says where they are.
To verify a claim about a novel, a reader must locate the chapters that describe the events the claim mentions. To answer a question about a long collection of documents, the reader may learn what to look for only after finding an initial piece of evidence.
As the context grows, models increasingly fail at this: on HotpotQA, the accuracy of Qwen3-8B drops by 16.6 points when its 8K tokens of Wikipedia passages grow to 128K tokens.

Inference-time remedies help the model find the evidence by reweighting attention toward relevant tokens during decoding \citep{ye2026dysco}, or by showing the model again the parts of the context that its attention from the question or the end of the prompt marks as relevant \citep{liu-etal-2025-selfelicit,zhao2026recontext}.
Their cues come either from the token being generated at each decoding step \citep{ye2026dysco}, or from the question and the prompt around it, whose text stays fixed even when ReContext repeats the selection after each replay \citep{liu-etal-2025-selfelicit,zhao2026recontext}.
In neither case does the model first work out what it still needs and then use that need to decide where to look back.

Skilled human readers decide differently.
Faced with a question about a long book, they need not reread the whole book: they work out what they still need, flip back to where that information appears, and reread just that part.
Such lookbacks are a routine part of reading, accounting for about 10--15\% of eye movements \citep{rayner1998}. Preventing readers from making them impairs comprehension \citep{schotter2014}, and good comprehenders look back more selectively at relevant earlier text than poorer comprehenders do \citep{murray1988}.
The key distinction is that what a reader needs to look for can change as the reading proceeds, rather than being fixed by the wording of the original question.

LLMs exhibit a similar pattern.
When we ask a model to state in a short line what it still needs to find, the attention of its retrieval heads \citep{wu2025retrieval,zhang-etal-2025-query-focused} while generating that line points to the evidence far more often than their attention to the question does.
On HotpotQA-128K, the passages selected by Qwen3-8B's own line contain a gold passage for 57.1\% of questions, compared with 24.2\% when the question itself is used as the cue. For Qwen3-4B, the corresponding figures are 48.5\% and 23.7\% (\S\ref{sec:llama}).
The question names what is asked, not what must be read to answer it, and the model's statement of what is missing names the latter.

Building on this observation, we propose \textbf{\ours{}}, a training-free inference framework that enables an LLM to read back and forth over a long context, guided by its own evolving information need.
Before answering, the model writes a short line stating what it still needs to find.
The attention elicited while generating this line, read through the model's retrieval heads, ranks passages in the context, and the highest-ranked passages not yet reread are appended verbatim to the decoding trajectory.
The model then states what is still missing in light of what it has reread, looks back again, and answers once it has what it needs.
Compared with prior methods, \ours{} changes what the model reads rather than modifying how it attends, and takes its cue from the model's own statement of what is missing rather than from the original question.
Because this cue is regenerated after each lookback, each read can follow from what the previous one found.

We evaluate \ours{} with Qwen3-4B, Qwen3-8B, and Llama-3.1-8B on six long-context benchmarks spanning question answering over Wikipedia and novels, multiple-choice reading, and claim verification. \ours{} improves the average accuracy of Qwen3-4B and Qwen3-8B by 40\% and 43\% relative to the vanilla model, while generally outperforming the baselines.
It also transfers to Gemma 4 12B, a third model family with a different attention design: with retrieval heads that we select ourselves through a simple task-independent procedure, \ours{} improves over the vanilla model by 11.0 points on 2Wiki and 11.3 points on HotpotQA-128K.
Ablations show that the gains come from what is reread: keeping the model's statements but selecting passages with the attention of the prompt's last tokens or at random removes the gain on HotpotQA.
The gains hold at every context length up to 128K tokens, widen with length on HotpotQA, and track the quality of the model's self-generated cue: of the three model families, only Llama-3.1-8B, whose own statement points to gold passages less often than its question does, gains little.

Together, these results establish self-cued back-and-forth reading as a simple way for an LLM to decide what to reread from its own account of what is still missing.
Rather than relying only on the original question to determine where relevant information lies, \ours{} lets the model's information need evolve as it reads, and uses that evolving need to guide subsequent lookbacks.

\section{Related Work}\label{sec:related}

\paragraph{Long-context utilization.}
The context windows of LLMs have grown through positional extrapolation and long-context training \citep{peng2024yarn,yang2025qwen3,grattafiori2024llama}, and models can even keep training on the context at test time \citep{tandon2025end}.
Yet a longer window does not guarantee that the model uses it: accuracy drops as the input grows and depends on where the evidence sits, even on simple tasks \citep{liu-etal-2024-lost,contextrot,yen2025helmet,bai-etal-2024-longbench,zhang-etal-2024-bench}.

\paragraph{Attention-based inference-time methods.}
One line of work improves long-context accuracy at inference time by acting on attention.
Calibrating the positional bias of attention \citep{hsieh-etal-2024-found} or scaling attention uniformly \citep{chen2026critical} reshapes every attention distribution, and DySCO up-weights, at each decoding step, the context tokens selected by a set of retrieval heads \citep{ye2026dysco}.
Retrieval heads are a small set of attention heads that retrieve relevant information from long inputs \citep{wu2025retrieval}, and their query-focused variant ranks the context by its relevance to a query \citep{zhang-etal-2025-query-focused}.
\ours{} reads the same kind of heads, but uses them to choose which passages the model rereads rather than to reweight its attention, and it queries them with the model's own statement of what it still needs rather than with the question or the token being generated.

\paragraph{Rereading and evidence replay.}
Several methods let the model see relevant parts of its input again, from reading the question twice \citep{xu-etal-2024-reading} to reordering documents by the attention they receive \citep{peysakhovich2023attention}.
InfiniRetri, SelfElicit and ReContext keep, highlight or replay the context selected by the attention of the question or of the prompt's final tokens \citep{ye2025infinite,liu-etal-2025-selfelicit,zhao2026recontext}, Attrieval appends facts retrieved by the attention of the model's chain of thought \citep{zhang2025attention}, and H2S is trained to highlight and summarize the evidence before answering \citep{xia2026highlight}.
In \ours{}, where to look is decided neither by the question or the prompt, which stay fixed while the model reads, nor by a free-form chain of thought, but by a short statement in which the model names the information it still lacks.
The statement is rewritten after each lookback, so each read can follow from what the previous one found (\S\ref{sec:example}).

\paragraph{Retrieval and memory scaffolds.}
Another line builds systems around the model.
Retrieval-augmented generation selects passages with an external retriever \citep{NEURIPS2020_6b493230,10.1561/1500000019,zhang2024jasper,10.1145/3770855.3818844}, queried with the input, with intermediate reasoning or follow-up questions \citep{trivedi-etal-2023-interleaving,press-etal-2023-measuring}, or with a draft of the next sentence \citep{jiang-etal-2023-active}.
Reading agents and memory systems compress a long input into summaries, notes or a fixed-size memory that the model navigates or looks up \citep{chen2023walking,3692070.3693124,xu2025amem,yu2026memagent}, sometimes rereading the input when the memory falls short \citep{ji2026memreread}, with many LLM calls per input or with reinforcement learning.
\ours{} needs no retriever, memory or training: the model's own attention selects passages that are copied verbatim, and the context is prefilled only once.

\section{\ours{}}\label{sec:method}

\begin{figure*}[t]
    \centering
    \includegraphics[width=1\linewidth]{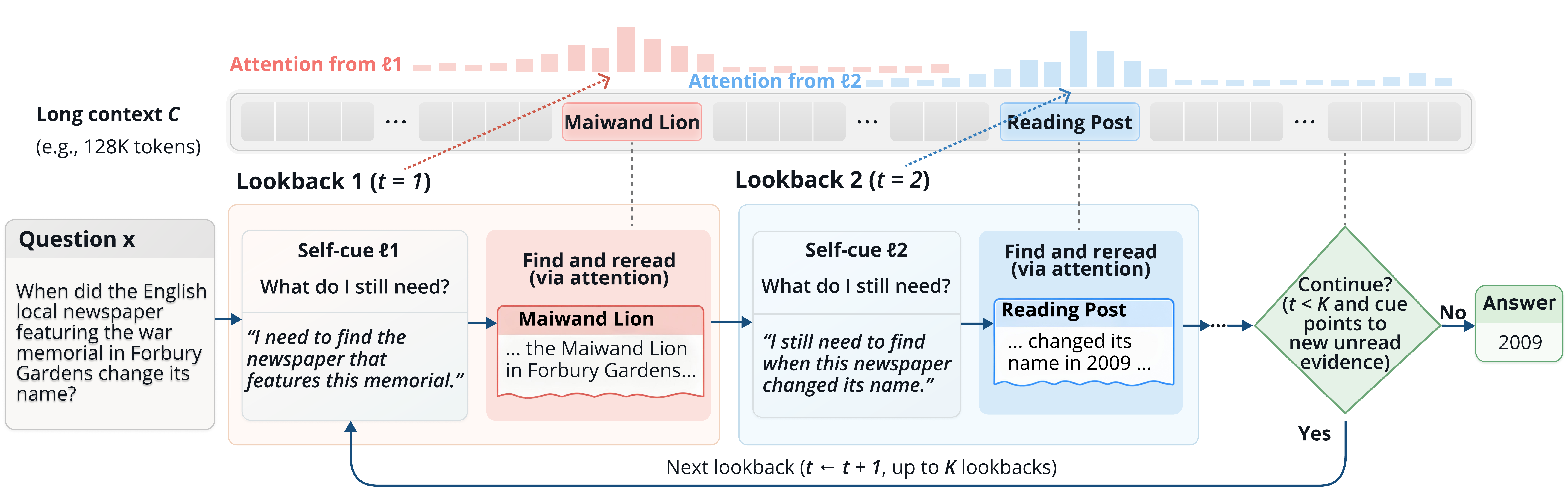}
    \caption{Overview of FlipBack. Given a long context and a question, the model generates a short self-cue stating what information it still needs. Attention from the model's retrieval heads identifies relevant unread passages, which are copied verbatim into the decoding trajectory for rereading. The model then generates a new self-cue in light of the retrieved evidence and repeats the process for up to $K$ lookbacks, optionally stopping early when the cue no longer points to new evidence.}

    \label{fig:overview}
\end{figure*}

\ours{} turns a single pass over a long context into back-and-forth reading (Figure~\ref{fig:overview}).
Before answering, the model repeatedly looks back: it states what it still needs to find, and the passages that its own attention links to this statement are read again.
Each lookback is thus cued by the model itself rather than by the question or an external retriever, and the cue changes as the reading proceeds.
The whole process runs within a single decoding trajectory: the context is prefilled once, and every statement and reread passage is appended to the same KV cache.

\subsection{Setup}
Let the input consist of a long context $C$ followed by a question $x$.
We split $C$ into passages $s_1,\dots,s_N$, using the document or paragraph boundaries that the context provides and fixed-size blocks otherwise.
\ours{} reads attention from a small set $\mathcal{H}$ of retrieval heads \citep{wu2025retrieval} in the query-focused form of \citet{zhang-etal-2025-query-focused}, whose attention concentrates on the context relevant to the current query. The heads are detected once per model and shared across tasks.
For simplicity, we use the QRHead sets released with DySCO \citep{ye2026dysco} where they exist, which were selected independently of our benchmarks and of our cue. For a model without one, we select heads ourselves by their attention to the needles in a few synthetic multi-needle inputs (App.~\ref{app:gemma}). Selecting heads by how well the statement's attention finds the evidence, per model or per task, could make \ours{} stronger still (see Limitations).
After prefilling $C$ and $x$, \ours{} performs lookbacks $t=1,2,\dots$, keeping the set $R_t$ of passages reread so far ($R_0=\emptyset$).

\subsection{Self-Cued Lookback}
Each lookback starts with the model stating what is missing.
\ours{} appends a short prompt that asks for it (e.g., \emph{``To answer this, I first need to find:''} for the first lookback and \emph{``What I still need to find:''} afterwards), and the model continues with a brief statement $\ell_t$ of at most 24 tokens in its own words, such as a character, an event or a fact that the answer depends on.
Because $\ell_t$ is written after the question and after all earlier lookbacks, it can ask for information that the question does not mention, for instance a detail that the previous lookback has just revealed to matter.

The statement then serves as the cue for where to look back.
While the model writes $\ell_t$, its retrieval heads attend from the new tokens to the context, and the attention mass they place on a passage measures how much the model's own statement points to it.
With $A_h(i,j)$ the attention weight of head $h$ from position $i$ to position $j$, the relevance of passage $s$ in lookback $t$ is
\begin{equation}
  r_t(s) \;=\; \frac{1}{|\mathcal{H}|\,|P_t|} \sum_{h\in\mathcal{H}} \sum_{i\in P_t} \sum_{j\in s} A_h(i,j),
  \label{eq:cue}
\end{equation}
where $P_t$ is a set of positions in $\ell_t$ from which the cue is read, and $j$ ranges over the tokens of $s$ in the context and in any earlier reread copy of it.
The question and the prompt template are never candidates, so the cue ranks only passages of the context.
Because the statement settles on what it asks for as it is written, we take $P_t$ to be its last few positions, and we smooth each head's attention over decoding steps with an exponential moving average to reduce noise.

\subsection{Reading Back}
\ours{} selects the $n$ passages with the highest relevance that have not been reread yet,
\begin{equation}
  S_t \;=\; \operatorname{top-}n_{\,s\notin R_{t-1}}\; r_t(s),
  \qquad R_t \;=\; R_{t-1}\cup S_t,
  \label{eq:select}
\end{equation}
and appends them to the trajectory verbatim, in document order, under a short header (e.g., \emph{``Evidence $t$ (from the document):''}).
Copying the passages, rather than reweighting attention to them, places the evidence next to the point of generation, where the model reads it with less competition from the rest of the context, and leaves the model's weights and attention unchanged.
Because the reread passages stay in the trajectory, the next statement $\ell_{t+1}$ is written in light of them, so the reading moves back and forth: each lookback can follow from what the previous one found.

\subsection{Stopping and Answering}
\ours{} performs at most $K$ lookbacks and stops earlier when the model no longer asks for anything new.
Eq.~\ref{eq:cue} gives a natural signal for this: when the statement's attention falls mainly on passages that have already been reread, another lookback would return nothing new.
Writing $m_t^{\text{new}}=\max_{s\notin R_{t-1}} r_t(s)$ and $m_t^{\text{old}}=\sum_{s\in R_{t-1}} r_t(s)$, \ours{} stops before lookback $t>1$ rereads anything if $m_t^{\text{new}}<\rho\, m_t^{\text{old}}$ or $m_t^{\text{new}}<\tau$.
With $K{=}3$, the stopping signal keeps accuracy close to that of two fixed lookbacks while performing fewer on average (App.~\ref{app:res-rounds}), and for simplicity our experiments use $K{=}2$ fixed lookbacks.
After the last lookback, \ours{} appends the task's answer prompt and decodes the answer.

\paragraph{Cost.}
\ours{} prefills the context once and adds only the statements, the reread passages and the answer to the KV cache, without copying or truncating it.
The cue needs the attention of a few heads, which we obtain with a partial forward pass up to the layers that contain them, and only while the model writes its statements.
With Qwen3-8B on HotpotQA-128K, \ours{} takes 1.67$\times$ the model time of direct answering, with the same peak memory (\S\ref{sec:cost}).

\begin{table*}[t]
\centering
\small
\setlength{\tabcolsep}{3.6pt}
\resizebox{0.94\textwidth}{!}{%
\begin{tabular}{@{}l@{\hspace{8pt}}cccccc@{}}
\toprule
 & \textbf{HotpotQA-128K} & \textbf{2Wiki} & \textbf{InfBench-MC} & \textbf{CLIPPER} & \textbf{NovelHopQA} & \textbf{SagaScale} \\
\midrule
\rowcolor{black!8}[0pt][0pt]
\multicolumn{7}{@{}l}{\textbf{Qwen3-4B}} \\
Vanilla            & 30.3 & 45.0 & \rkB{57.5} & 42.0 & 16.5 & 8.8 \\
UniAttnS           & 28.8 & \rkB{47.0} & 53.5 & \rkB{44.0} & 18.0 & 5.5 \\
DySCO              & 34.3 & 45.5 & 55.0 & 36.5 & 18.0 & 9.9 \\
ReContext          & 30.3 & \rkB{47.0} & 56.0 & 42.5 & \rkB{19.0} & \rkB{11.0} \\
A-MEM              & \rkB{34.8} & 45.5 & 52.5 & 38.5 & \rkB{19.0} & 9.9 \\
\ours{} (ours)     & \rkA{\textbf{51.5}} & \rkA{\textbf{70.5}} & \rkA{61.0} & \rkA{\textbf{53.5}} & \rkA{\textbf{27.0}} & \rkA{17.6} \\
\midrule
\rowcolor{black!8}[0pt][0pt]
\multicolumn{7}{@{}l}{\textbf{Llama-3.1-8B-Instruct}} \\
Vanilla            & 46.4 & 49.5 & 64.5 & 36.0 & \rkB{33.5} & \rkB{33.0} \\
UniAttnS           & \rkB{47.1} & 48.5 & 63.5 & 36.5 & 33.0 & 31.9 \\
DySCO              & 44.2 & 50.5 & 64.5 & \rkB{37.5} & \rkA{34.5} & \rkA{34.1} \\
ReContext          & 46.7 & 46.0 & \rkA{69.0} & 24.0 & 29.0 & 25.3 \\
A-MEM              & 39.8 & \rkB{51.5} & 60.5 & 29.5 & 31.5 & 26.4 \\
\ours{} (ours)     & \rkA{48.2} & \rkA{56.5} & \rkB{67.0} & \rkA{40.5} & 33.0 & 31.9 \\
\midrule
\rowcolor{black!8}[0pt][0pt]
\multicolumn{7}{@{}l}{\textbf{Qwen3-8B}} \\
Vanilla            & 42.4 & 45.0 & 65.0 & \rkB{40.0} & \rkB{25.0} & 6.6 \\
UniAttnS           & 43.4 & 44.0 & 64.0 & 35.5 & 24.5 & 7.7 \\
DySCO              & \rkB{44.9} & 44.5 & \rkA{69.0} & 39.0 & 24.5 & 7.7 \\
ReContext          & 44.4 & \rkB{47.5} & 65.0 & 39.5 & 24.5 & 9.9 \\
A-MEM              & 38.9 & 46.0 & 57.0 & 33.5 & 21.5 & \rkB{18.7} \\
\ours{} (ours)     & \rkA{\textbf{56.1}} & \rkA{\textbf{80.0}} & \rkB{68.0} & \rkA{\textbf{57.5}} & \rkA{\textbf{34.5}} & \rkA{25.3} \\
\bottomrule
\end{tabular}
}
\caption{Main results across six long-context tasks. Dark and light shading highlight the strongest scores per model and benchmark. Bold indicates best and significantly better than the second best (paired bootstrap, $p<0.05$).}
\label{tab:main}
\end{table*}

\section{Experiments}\label{sec:experiments}

\subsection{Experimental Setup}\label{sec:setup}

\paragraph{Datasets.}
We evaluate on six long-context benchmarks that span question answering over Wikipedia, reading of novels and claim verification.

\textbf{HotpotQA-128K} \citep{yang-etal-2018-hotpotqa} asks questions over 128K tokens of Wikipedia passages \citep{yen2025helmet}.
\textbf{2Wiki} \citep{ho-etal-2020-constructing,bai-etal-2024-longbench} asks multi-hop questions over shorter contexts.
\textbf{InfBench-MC} \citep{zhang-etal-2024-bench} is multiple-choice question answering over novels, \textbf{CLIPPER} \citep{pham2025clipper} asks the model to verify true/false claims about novels, \textbf{NovelHopQA} \citep{gupta-etal-2025-novelhopqa} asks one- and two-hop questions about novels, and \textbf{SagaScale} \citep{du2025sagascale} asks questions about whole novels.
To fit the 128K window, we drop HotpotQA-128K prompts above 130,100 tokens and keep novels or novel windows under 120K tokens on the book benchmarks, following the 128K settings of HELMET and DySCO where they exist (App.~\ref{app:benchmarks} lists every filter).

We report substring exact match (SubEM) on HotpotQA-128K, NovelHopQA and SagaScale, accuracy on InfBench-MC, paired accuracy on CLIPPER (a pair counts as correct only if both of its claims are), and on 2Wiki the accuracy at a token-F1 threshold of 0.5, following HELMET, DySCO and LongBench. App.~\ref{app:judge} confirms the gains with an LLM judge.
To study context length, we also use versions of HotpotQA and 2Wiki padded to lengths from 8K to 128K tokens (\S\ref{sec:length}).
App.~\ref{app:benchmarks} gives dataset details.

\paragraph{Models.}
We evaluate Qwen3-4B, Qwen3-8B \citep{yang2025qwen3} and Llama-3.1-8B-Instruct \citep{grattafiori2024llama} with thinking disabled and greedy decoding.
Following \citet{yang2025qwen3} and \citet{ye2026dysco}, we extend the context window of the Qwen3 models to 128K tokens with YaRN \citep{peng2024yarn}.
To test another model family, we also run Gemma 4 12B \citep{team2026gemma} on 2Wiki and HotpotQA-128K (App.~\ref{app:gemma}).
For \ours{}, we use the retrieval heads that DySCO releases for each model (for Gemma 4, heads we select ourselves) and perform $K{=}2$ lookbacks without early stopping, rereading $n{=}2$ passages in each.
Passages are the documents of HotpotQA and blocks of about 128 tokens elsewhere. Details are presented in Appendix~\ref{app:impl}.

\paragraph{Baselines.}
We compare \ours{} with inference-time methods that need no training.
\textbf{Vanilla} answers directly from the full context.
\textbf{DySCO} \citep{ye2026dysco} up-weights attention to the tokens that the same retrieval heads select at each decoding step, and \textbf{UniAttnS} \citep{chen2026critical} sharpens all attention uniformly.
\textbf{ReContext} \citep{zhao2026recontext} recursively replays the spans of the context that attention selects, and \textbf{A-MEM} \citep{xu2025amem}, an agentic memory system, stores the context as linked notes and answers from the notes it retrieves for the question.
App.~\ref{app:baselines} describes each baseline in detail.

\subsection{Main Results}\label{sec:main-results}

\paragraph{\ours{} generally outperforms the baselines.}
As shown in Table~\ref{tab:main}, \ours{} generally outperforms the baselines across datasets and models.
Averaged over the six benchmarks, it improves over Vanilla by 13.5 points with Qwen3-4B and by 16.2 points with Qwen3-8B, and it is 12.6 and 15.1 points above the strongest baseline, ReContext.
Its average is significantly higher than those of Vanilla, UniAttnS and DySCO with both models.
UniAttnS and DySCO reweight attention but leave what the model reads unchanged, while ReContext and A-MEM choose what to reread or retrieve with cues fixed by the prompt and the question rather than with the model's own statement of what is missing.
With Llama-3.1-8B the average gain is smaller (2.4 points), although \ours{} still has the highest average (46.2 vs.\ 44.2 for DySCO), and \S\ref{sec:llama} shows that this model's statement is a poorer cue.
On Gemma 4 12B, a third model family with a different attention design whose retrieval heads we select ourselves, \ours{} improves over Vanilla by 11.0 points on 2Wiki and 11.3 on HotpotQA-128K (App.~\ref{app:gemma}).

\paragraph{The gains hold across task types.}
On the book-length benchmarks, which test claim verification (CLIPPER) and question answering over novels (NovelHopQA, SagaScale) and where the answer can depend on events spread across chapters, \ours{} improves over Vanilla by 11.5 and 17.5 points on CLIPPER with Qwen3-4B and Qwen3-8B, by 10.5 and 9.5 points on NovelHopQA, and by 8.8 and 18.7 points on SagaScale, where Qwen3-8B's accuracy rises from 6.6 to 25.3. On CLIPPER and NovelHopQA, it is significantly better than the second-best method with both models.
On multi-document question answering over Wikipedia, it adds 21.2 and 13.6 points on HotpotQA-128K and 25.5 and 35.0 points on 2Wiki.
The gain is smallest on multiple-choice reading (InfBench-MC, 3.5 and 3.0 points), where Vanilla is already strongest and DySCO is slightly ahead with Qwen3-8B (69.0 vs.\ 68.0).
The gains also hold under an LLM judge that is insensitive to answer length: \ours{} improves judged accuracy over Vanilla on all four free-text benchmarks with both Qwen3 models, by 9.9 to 37.0 points, while UniAttnS and DySCO stay within 4 points of Vanilla (App.~\ref{app:judge}).

\subsection{Ablations}\label{sec:ablations}

\begin{table}[t]
\centering
\footnotesize
\setlength{\tabcolsep}{1.5pt}
\begin{tabular}{@{}lcccc@{}}
\toprule
 & \begin{tabular}[b]{@{}c@{}}Hotpot\\128K\end{tabular}
 & 2Wiki
 & \begin{tabular}[b]{@{}c@{}}Inf-\\MC\end{tabular}
 & \begin{tabular}[b]{@{}c@{}}CLIP-\\PER\end{tabular} \\
\midrule
Vanilla                                   & 42.4 & 45.0 & 65.0 & 40.0 \\
\ours{}                                    & \best{56.1} & \best{80.0} & \best{68.0} & \second{57.5} \\
\quad BM25 + statement              & 47.5 & 46.0 & 61.5 & 54.5 \\
\quad Embedding + statement         & \second{51.5} & 51.0 & 62.5 & \best{58.5} \\
\quad BM25 + question                     & 43.4 & 48.0 & 65.5 & 27.0 \\
\quad Embedding + question                & 46.5 & 54.5 & \second{67.0} & 42.5 \\
\quad self-quoted                          & 45.5 & \second{65.0} & 63.5 & 45.0 \\
\bottomrule
\end{tabular}
\caption{What drives the read (Qwen3-8B; metrics as in Table~\ref{tab:main}). The reread passages are chosen by BM25 or an embedding model with the statement or the question as the query, or are quoted by the model itself instead of copied; everything else is as in \ours{}. Bold: best; underlined: second best.}
\label{tab:ablation}
\end{table}

\paragraph{The gain comes from what is reread.}\label{sec:cue}
Table~\ref{tab:ablation} keeps everything else fixed and changes only how the reread passages are chosen.

With an external retriever in place of the model's attention, the statement is a better query than the question on HotpotQA-128K and CLIPPER, with both BM25 and an embedding model (Stella-1.5B; \citealp{zhang2024jasper}), and BM25 with the question gains at most 3 points over Vanilla.
\ours{}, which matches the statement with the model's own attention and needs no external retriever, is ahead of both retrievers on three of the four benchmarks. On CLIPPER, the embedding model with the statement scores highest.
Letting the model quote the passages itself instead of copying the passages selected by the self-cue (self-quoted) helps on the shorter 2Wiki benchmark, improving from 45.0 to 65.0, but provides much smaller gains on the long-context benchmarks.

Keeping \ours{}'s statements but pasting spans chosen by the attention of the prompt's last tokens or at random removes the gain on HotpotQA at both 64K and 128K, while computing the cue without pasting leaves accuracy at the level of Vanilla, 17.0 and 15.9 points below \ours{} (Table~\ref{tab:kill} and App.~\ref{app:res-nopaste}).

Together, these ablations show that the improvement does not come from generating an intermediate statement alone or from rereading arbitrary context. Rather, it depends on using the model's self-generated information need to identify which passages to reread, and then placing those passages back into the decoding trajectory.

\begin{table}[t]
\centering
\footnotesize
\setlength{\tabcolsep}{3pt}
\begin{tabular}{@{}lccccc@{}}
\toprule
Rounds & \begin{tabular}[b]{@{}c@{}}Hotpot\\128K\end{tabular}
 & \begin{tabular}[b]{@{}c@{}}Inf-\\MC\end{tabular}
 & \begin{tabular}[b]{@{}c@{}}CLIP-\\PER\end{tabular}
 & \begin{tabular}[b]{@{}c@{}}Novel-\\HopQA\end{tabular}
 & \begin{tabular}[b]{@{}c@{}}Saga-\\Scale\end{tabular} \\
\midrule
0 (Vanilla)       & 42.4  & 65.0 & 40.0 & 25.0 & 6.6 \\
1                 & 53.5  & 63.0 & 51.5 & \best{37.0} & 22.0 \\
2                 & 56.1 & \best{68.0} & 57.5 & 34.5 & \best{25.3} \\
3                 & \best{59.1} & 65.5 & 58.5 & 31.5 & 19.8 \\
4                 & 54.5 & 65.5 & \best{59.5} & 28.5 & 20.9 \\
\bottomrule
\end{tabular}
\caption{Number of read rounds (Qwen3-8B) for \ours{} on each benchmark, on the full test sets.}
\label{tab:rounds}
\end{table}

\paragraph{Two lookbacks are enough, and more can help in some cases.}\label{sec:rounds}
Table~\ref{tab:rounds} varies the number of lookbacks.
The first round brings most of the gain on four of the five benchmarks.
A second round adds 6.0 points on CLIPPER, 5.0 on InfBench-MC, 3.3 on SagaScale and 2.5 on HotpotQA-128K.
Additional rounds may improve accuracy further in some cases, as with a third round on HotpotQA-128K (59.1) and a fourth on CLIPPER (59.5), while on NovelHopQA each further round lowers accuracy, as later reads rarely land on a gold paragraph.
Stopping adaptively per question, with at most three lookbacks, performs 1.0 to 1.9 lookbacks on average and stays within 2.5 points of two fixed rounds, while two fixed lookbacks remain more accurate on three of the five benchmarks (App.~\ref{app:res-rounds}).

\definecolor{budCtl}{HTML}{C3C2B7}
\definecolor{budOurs}{HTML}{1BAF7A}
\pgfplotsset{
  budget panel/.style={
    xbar, bar width=6.5pt, bar shift=0pt,
    scale only axis, width=2.35cm, height=1.75cm,
    xmin=0, xmax=95, ymin=0.45, ymax=4.55, y dir=reverse,
    xtick={0,20,40,60,80}, ytick={1,2,3,4},
    xticklabel={\pgfmathprintnumber[assume math mode=true]{\tick}},
    tick label style={font=\footnotesize},
    xticklabel style={text=black!60},
    axis line style={draw=none}, tick style={draw=none},
    xmajorgrids, major grid style={draw=black!12, line width=0.4pt},
    title style={font=\footnotesize, yshift=2pt},
    point meta=x,
    nodes near coords={\pgfmathprintnumber[fixed, fixed zerofill, precision=1, assume math mode=true]{\pgfplotspointmeta}},
    every node near coord/.append style={font=\scriptsize, text=black!80, inner sep=1.5pt},
    clip=false,
  },
  budget ctl/.style={fill=budCtl, draw=none},
  budget ours/.style={fill=budOurs, draw=none},
}
\tikzset{budget vanilla/.style={draw=black!70, line width=0.6pt, dash pattern=on 2pt off 1.5pt}}
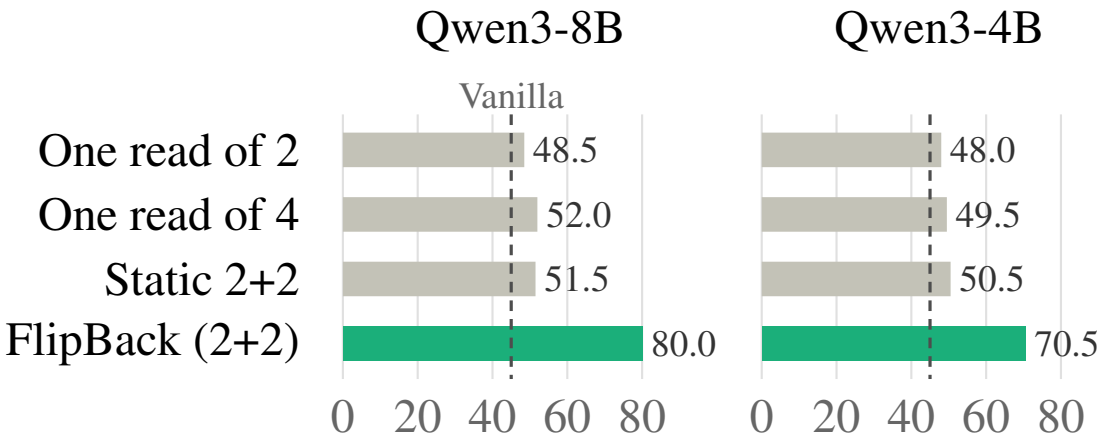
\begin{figure}[t]
\centering
\begin{tikzpicture}
\begin{axis}[budget panel, name=b8, title={Qwen3-8B},
  yticklabels={One read of 2, One read of 4, Static 2+2, \ours{} (2+2)}]
\addplot[budget ctl] coordinates {
  (48.5,1)
  (52.0,2)
  (51.5,3)
};
\addplot[budget ours] coordinates {
  (80.0,4)
};
\draw[budget vanilla] (axis cs:45,0.45) -- (axis cs:45,4.55);
\node[font=\scriptsize, text=black!60, anchor=south, inner sep=1pt] at (axis cs:45,0.45) {Vanilla};
\end{axis}
\begin{axis}[budget panel, at={(b8.south east)}, anchor=south west, xshift=0.42cm, title={Qwen3-4B},
  yticklabels={}]
\addplot[budget ctl] coordinates {
  (48.0,1)
  (49.5,2)
  (50.5,3)
};
\addplot[budget ours] coordinates {
  (70.5,4)
};
\draw[budget vanilla] (axis cs:45,0.45) -- (axis cs:45,4.55);
\end{axis}
\end{tikzpicture}
\caption{2Wiki accuracy (token-F1${}\geq{}$0.5) at a fixed budget of four reread passages, with the first lookback alone (\emph{one read of 2}) for reference. \emph{One read of 4}: the first statement's top four passages, reread at once. \emph{Static 2+2}: two lookbacks, but the second rereads the first statement's passages ranked 3--4. Dashed line: Vanilla.}
\label{fig:budget}
\end{figure}

\paragraph{The second lookback at a fixed reading budget.}
The comparison across numbers of lookbacks also changes the number of passages reread: one lookback reads two passages, whereas two lookbacks read four.
To isolate the effect of updating the cue, we therefore compare \ours{} with a fixed four-passage budget on 2Wiki (Figure~\ref{fig:budget}).
In the \emph{one read of 4} control, all four passages are selected by the first statement and reread at once, without generating a second statement.
With Qwen3-8B, this control reaches 52.0, compared with 80.0 for \ours{}. With Qwen3-4B, it reaches 49.5, compared with 70.5.

As an additional control, \emph{static 2+2} keeps the two-round format but chooses the second-round passages from ranks 3--4 of the first cue.
It reaches 51.5 with Qwen3-8B and 50.5 with Qwen3-4B, again well below \ours{}.
Because this control may introduce a mismatch between the second statement and the passages reread after it, we treat the one-read-of-4 comparison as the cleaner test.

\subsection{Analysis}\label{sec:analysis}

\definecolor{lenDys}{HTML}{8E5BB5}
\definecolor{lenRc}{HTML}{9C6B30}
\definecolor{lenAm}{HTML}{2A78D6}
\definecolor{lenVan}{HTML}{7A7974}
\definecolor{lenRtr}{HTML}{2A78D6}
\definecolor{lenCot}{HTML}{EB6834}
\definecolor{lenRcot}{HTML}{1BAF7A}
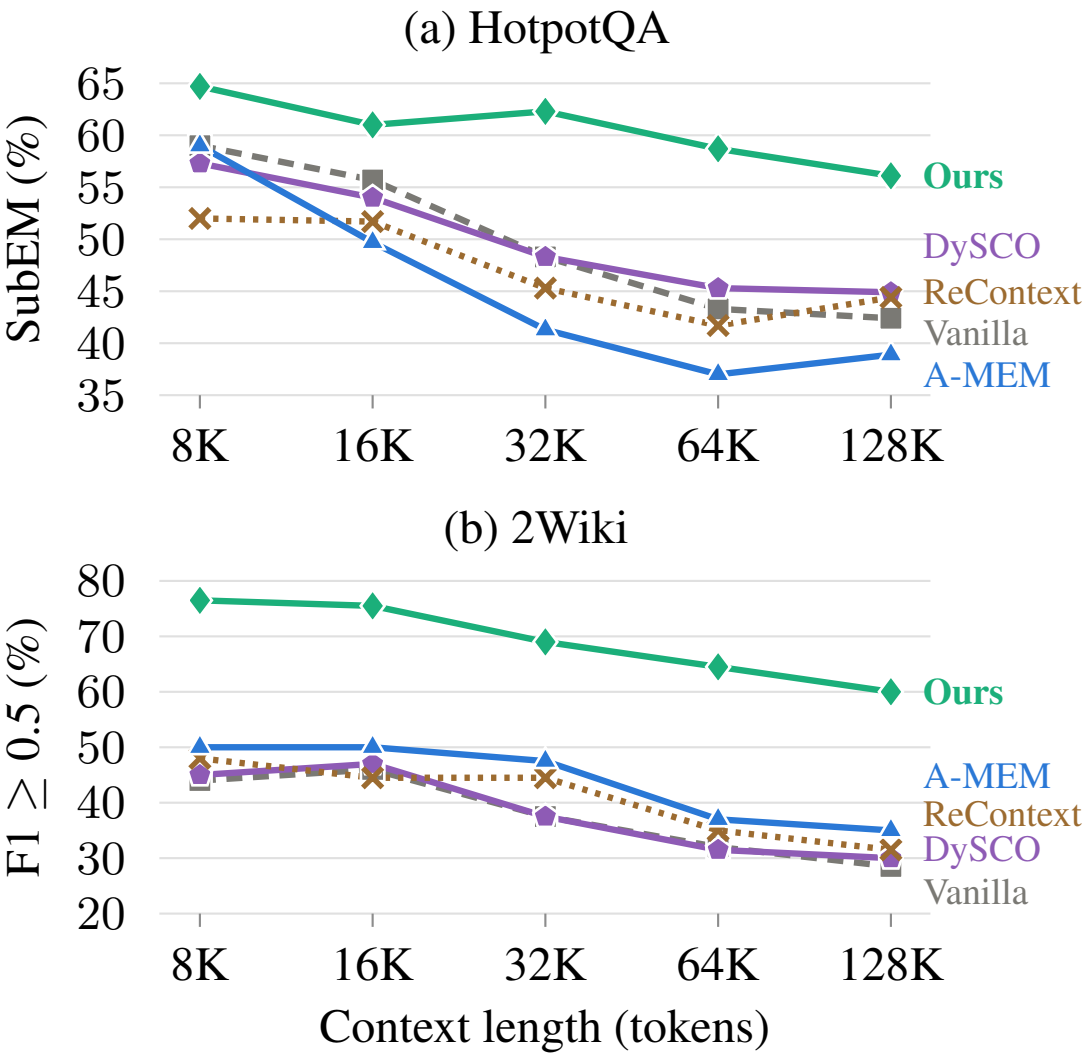
\begin{figure}[t]
\centering
{\footnotesize (a) HotpotQA}\\[-2pt]
\begin{tikzpicture}
\begin{axis}[
  scale only axis,
  width=\columnwidth-2.6cm, height=2.2cm,
  xmode=log, log basis x=2,
  xmin=6.8, xmax=150,
  ymin=35, ymax=67,
  xtick={8,16,32,64,128},
  xticklabels={8K,16K,32K,64K,128K},
  ytick={35,40,45,50,55,60,65},
  ylabel={SubEM (\%)},
  label style={font=\footnotesize},
  tick label style={font=\footnotesize},
  xlabel style={yshift=2pt},
  ylabel style={yshift=-2pt},
  axis x line*=bottom, axis y line*=left,
  axis line style={draw=none},
  xtick style={draw=black!45, line width=0.4pt},
  ytick style={draw=none},
  major tick length=2.5pt, tick align=outside,
  ymajorgrids, xmajorgrids=false,
  major grid style={draw=black!12, line width=0.4pt},
  clip=false,
  every axis plot/.append style={line width=1.2pt},
]

\addplot[color=lenVan, dash pattern=on 3pt off 2pt, mark=square*, mark size=2.2pt,
  mark options={solid, fill=lenVan, draw=white, line width=0.5pt}]
coordinates {
  (8,59.0)
  (16,55.7)
  (32,48.3)
  (64,43.3)
  (128,42.4)
};

\addplot[color=lenDys, solid, mark=pentagon*, mark size=2.4pt,
  mark options={fill=lenDys, draw=white, line width=0.5pt}]
coordinates {
  (8,57.3)
  (16,54.0)
  (32,48.3)
  (64,45.3)
  (128,44.9)
};

\addplot[color=lenRc, dash pattern=on 1pt off 1.5pt, mark=x, mark size=2.6pt, mark options={solid, line width=1pt}]
coordinates {
  (8,52.0)
  (16,51.7)
  (32,45.3)
  (64,41.7)
  (128,44.4)
};

\addplot[color=lenAm, solid, mark=triangle*, mark size=2.6pt, mark options={fill=lenAm, draw=white, line width=0.5pt}]
coordinates {
  (8,59.0)
  (16,49.7)
  (32,41.3)
  (64,37.0)
  (128,38.9)
};
\addplot[color=lenRcot, solid, mark=diamond*, mark size=3.0pt,
  mark options={fill=lenRcot, draw=white, line width=0.5pt}]
coordinates {
  (8,64.7)
  (16,61.0)
  (32,62.3)
  (64,58.7)
  (128,56.1)
};

\begin{scope}[every node/.style={anchor=west, font=\scriptsize, inner sep=1pt, text=black!80}]
  \node[text=lenRcot] at (axis cs:142,56.1) {\textbf{Ours}};
  \node[text=lenDys] at (axis cs:142,49.0) {DySCO};
  \node[text=lenRc] at (axis cs:142,45.0) {ReContext};
  \node[text=lenVan] at (axis cs:142,41.0) {Vanilla};
  \node[text=lenAm] at (axis cs:142,37.0) {A-MEM};
\end{scope}

\end{axis}
\end{tikzpicture}

\vspace{-2pt}
{\footnotesize (b) 2Wiki}\\[-2pt]
\begin{tikzpicture}
\begin{axis}[
  scale only axis,
  width=\columnwidth-2.6cm, height=2.2cm,
  xmode=log, log basis x=2,
  xmin=6.8, xmax=150,
  ymin=20, ymax=80,
  xtick={8,16,32,64,128},
  xticklabels={8K,16K,32K,64K,128K},
  ytick={20,30,40,50,60,70,80},
  xlabel={Context length (tokens)},
  ylabel={F1${}\geq{}$0.5 (\%)},
  label style={font=\footnotesize},
  tick label style={font=\footnotesize},
  xlabel style={yshift=2pt},
  ylabel style={yshift=-2pt},
  axis x line*=bottom, axis y line*=left,
  axis line style={draw=none},
  xtick style={draw=black!45, line width=0.4pt},
  ytick style={draw=none},
  major tick length=2.5pt, tick align=outside,
  ymajorgrids, xmajorgrids=false,
  major grid style={draw=black!12, line width=0.4pt},
  clip=false,
  every axis plot/.append style={line width=1.2pt},
]
\addplot[color=lenVan, dash pattern=on 3pt off 2pt, mark=square*, mark size=2.2pt,
  mark options={solid, fill=lenVan, draw=white, line width=0.5pt}]
coordinates {
  (8,44.0)
  (16,46.0)
  (32,37.5)
  (64,32.0)
  (128,28.5)
};
\addplot[color=lenDys, solid, mark=pentagon*, mark size=2.4pt,
  mark options={fill=lenDys, draw=white, line width=0.5pt}]
coordinates {
  (8,45.0)
  (16,47.0)
  (32,37.5)
  (64,31.5)
  (128,30.0)
};
\addplot[color=lenRc, dash pattern=on 1pt off 1.5pt, mark=x, mark size=2.6pt, mark options={solid, line width=1pt}]
coordinates {
  (8,48.0)
  (16,44.5)
  (32,44.5)
  (64,35.0)
  (128,31.5)
};
\addplot[color=lenAm, solid, mark=triangle*, mark size=2.6pt, mark options={fill=lenAm, draw=white, line width=0.5pt}]
coordinates {
  (8,50.0)
  (16,50.0)
  (32,47.5)
  (64,37.0)
  (128,35.0)
};
\addplot[color=lenRcot, solid, mark=diamond*, mark size=3.0pt,
  mark options={fill=lenRcot, draw=white, line width=0.5pt}]
coordinates {
  (8,76.5)
  (16,75.5)
  (32,69.0)
  (64,64.5)
  (128,60.0)
};
\begin{scope}[every node/.style={anchor=west, font=\scriptsize, inner sep=1pt, text=black!80}]
  \node[text=lenRcot] at (axis cs:142,60.0) {\textbf{Ours}};
  \node[text=lenAm] at (axis cs:142,45.0) {A-MEM};
  \node[text=lenRc] at (axis cs:142,38.0) {ReContext};
  \node[text=lenDys] at (axis cs:142,31.0) {DySCO};
  \node[text=lenVan] at (axis cs:142,24.0) {Vanilla};
\end{scope}
\end{axis}
\end{tikzpicture}
\caption{Accuracy of Qwen3-8B as a function of context length, on the same questions padded with distractor passages. (a) HotpotQA (SubEM, 300 questions from 8K to 64K; the 128K point uses the 198 questions of Table~\ref{tab:main}). (b) 2Wiki (token-F1${}\geq{}$0.5, 200 questions). DySCO stays within 2.5 points of Vanilla at every length in both panels.}
\label{fig:length}
\end{figure}

\begin{table}[t]
\centering
\footnotesize
\setlength{\tabcolsep}{3pt}
\begin{tabular}{@{}lccccc@{}}
\toprule
 & \multicolumn{3}{c}{Gold passage found (\%)} & \multicolumn{2}{c}{Gain} \\
\cmidrule(lr){2-4}\cmidrule(l){5-6}
Model & Question & Statement & Both & Hotpot & 2Wiki \\
\midrule
Qwen3-4B      & 23.7 & \best{48.5} & 65.2 & +21.2 & +25.5 \\
Qwen3-8B      & 24.2 & \best{57.1} & 72.2 & +13.6 & +35.0 \\
Llama-3.1-8B  & \best{33.2} & 27.7 & 34.7 & +1.8 & +7.0 \\
\bottomrule
\end{tabular}
\caption{The statement is a better cue than the question only when the model's attention follows it. Gold passage found: share of HotpotQA-128K questions whose picks include a gold passage, for the top two passages of the question's own attention (Question), the two picks of the first statement (Statement), and all four picks of \ours{} (Both). Gain: \ours{}'s gain over Vanilla in points.}
\label{tab:cue}
\end{table}

\paragraph{The gain holds as the context grows.}\label{sec:length}
We pad the same 300 HotpotQA questions with distractor passages to lengths from 8K to 64K tokens (Figure~\ref{fig:length}a).
\ours{} is 5.3 to 5.7 points above Vanilla at 8K and 16K and 13.6 to 15.3 points above it from 32K on.
In a bootstrap over the 300 questions, the gain at 32K and 64K exceeds that at 8K and 16K by 9.2 points (95\% CI 5.3 to 13.0; App.~\ref{app:res-length}).
Vanilla falls from 59.0 to 42.4 as the context grows, while the statement keeps finding the evidence: its first-round picks retrieve 33.1\% of the gold passages at 8K and 29.0\% at 128K, although chance drops from 3.6\% to 0.2\%.
Since the cue finds the evidence about as often at 8K as at 128K, the smaller gain at short lengths reflects a stronger Vanilla rather than a weaker cue.

On 2Wiki padded from 8K to 128K tokens (Figure~\ref{fig:length}b), \ours{} stays about 30 points above Vanilla at every length and well above every baseline, while Vanilla falls from 44.0 to 28.5.

\paragraph{A better cue gives a larger gain.}\label{sec:llama}
\ours{} works best when the model's statement guides its retrieval heads to the evidence, and Table~\ref{tab:cue} compares the statement with the question as a cue.
For the Qwen3 models, the two passages picked by the first statement's attention contain a gold passage for about twice as many HotpotQA-128K questions as the top two passages of the question's own attention (48.5\% vs.\ 23.7\% and 57.1\% vs.\ 24.2\%).
With Llama-3.1-8B-Instruct, the statement does worse than the question (27.7\% vs.\ 33.2\%), and its two reads together reach a gold passage for only 34.7\% of questions, against 65.2\% and 72.2\% for the Qwen3 models.
With Llama, \ours{} is 1.8 to 7.0 points above Vanilla on four benchmarks in Table~\ref{tab:main} and slightly below it on the other two, with no significant difference.
Since the gain follows the better cue in all three models, comparing the two cues on a few questions with labelled evidence can show in advance whether \ours{} will help.

\paragraph{\ours{} costs 1.67$\times$ direct answering in model time.}\label{sec:cost}
We time each method on 51 HotpotQA-128K questions with Qwen3-8B, one question at a time, each method in its own run on a single GH200 GPU.
Counting only the time spent in the model, Vanilla takes 25.8 seconds per question and \ours{} 1.67$\times$ as long (95\% CI 1.48 to 1.87), against 0.96$\times$ for UniAttnS and 1.42$\times$ for DySCO, and \ours{} uses the same peak GPU memory as Vanilla.
End to end, including about 25 seconds per question that our pipeline spends outside the model for every method, \ours{} takes 1.29$\times$ the wall-clock time of Vanilla, and 1.46$\times$ on SagaScale (App.~\ref{app:cost}).
The extra time comes from the text the model generates before answering, the probe passes through layers 0--24 of the model's 36 while the statements are written, and the prefill of about 510 reread tokens. The 128K-token context itself is prefilled only once.
By comparison, ReContext spends 93.6 seconds per question in the model and A-MEM 383.4 seconds, almost all of it to build its memory (about 425 LLM calls per question), that is, 2.2$\times$ and 8.9$\times$ the model time of \ours{} (App.~\ref{app:cost}).

\begin{table}[t]
\centering
\small
\setlength{\tabcolsep}{4pt}
\renewcommand{\arraystretch}{1.1}
\begin{tabular}{@{}p{0.2\columnwidth}>{\raggedright\arraybackslash}p{0.76\columnwidth}@{}}
\toprule
Question & What is the place of birth of the director of film Gunsmoke (Film)? \\
\midrule
Statement 1 & \emph{Who is the director of the film ``Gunsmoke'' (Film)?} \\
Read 1 & ``Gunsmoke is a 1953 American Western film directed by \textbf{Nathan Juran} and starring Audie Murphy [\ldots]'' \\
Statement 2 & \emph{What is the place of birth of \textbf{Nathan Juran}?} \\
Read 2 & ``Juran was born to a Jewish family in \textbf{Gura Humorului}, Austro-Hungarian Empire (now Romania).'' \\
\midrule
\ours{} & Gura Humorului \cmark \\
Static 2+2 & Big Bear Lake, California \xmark{} \quad (read 2: ``[\ldots] Filming took place in Big Bear Lake, California.'') \\
Vanilla & Fredrikstad \xmark \\
\bottomrule
\end{tabular}
\caption{A 2Wiki question answered by Qwen3-8B. The second statement asks for a name that only the first read revealed. Static 2+2 shares the first statement, read and second statement, but rereads the first statement's passages ranked 3--4.}
\label{tab:example}
\end{table}

\paragraph{Qualitative study: the second lookback follows from the first.}\label{sec:example}
Table~\ref{tab:example} shows a 2Wiki question that Vanilla answers wrongly.
\ours{}'s first statement asks for the film's director, and its first read returns the passage that names him, Nathan Juran.
The second statement then asks for Nathan Juran's place of birth, a name that appears neither in the question nor in the first statement, and the second read returns his biography, which gives the answer.
When the second read instead takes the first statement's passages ranked 3--4 (static 2+2), it returns the film's production notes, and the model answers with the filming location.
Here the second read depends on a name that only the first read revealed, which a cue fixed before reading could not have asked for.

\section{Conclusion}\label{sec:conclusion}
We presented \ours{}, a training-free inference framework that lets an LLM read a long context back and forth, guided by its own statements of what it still needs.
With the Qwen3 models, the attention of a few retrieval heads on such a statement finds the evidence about twice as often as their attention from the question.
Rereading the passages it selects verbatim, within a single decoding pass, improves accuracy on question answering over Wikipedia and novels, multiple-choice reading and claim verification.
The gains hold with the Qwen3 models and with Gemma 4, at 1.67$\times$ the model time of direct answering with Qwen3-8B on HotpotQA-128K.
Our analyses show that the gain comes from what is reread, holds as the context grows to 128K tokens, and benefits from a cue that evolves, so that a later lookback can follow from what an earlier one found.
More broadly, these results suggest that a model's own account of what it does not yet know is a useful signal for where to look, and that teaching models to state this need more precisely is a promising direction for long-context reading.

\section*{Limitations}
\ours{} relies on retrieval heads whose attention follows the model's own statement of what it needs.
We use the QRHead sets released with DySCO for the Qwen3 and Llama models and heads selected by a task-independent procedure for Gemma 4 (App.~\ref{app:gemma}), without selecting heads for our cue or for any task.
Choosing the heads per model, or per task, by how well the statement's attention finds the evidence on development data could improve \ours{} further, and we leave this calibration to future work.
The dependence on the heads also limits which models benefit: for Llama-3.1-8B, whose statements point to the evidence less often than its question does (Table~\ref{tab:cue}), the gains are small and not significant.
Training the model to write statements that its own heads can follow, for instance with preference optimization, is a natural extension beyond our training-free setting.
\ours{} also needs access to the model's attention weights, so it does not apply to models served only through an API, and it takes 1.67$\times$ the model time of direct answering (\S\ref{sec:cost}).

\section*{Ethical Considerations}
\ours{} is a training-free inference method that changes which parts of a given context a model rereads before answering. It does not change the model's weights, adds no data or knowledge, and gives the model access to nothing beyond the context it is given.
It therefore inherits the biases, factual errors and other risks of the underlying model, and like any improvement in long-context reading, it could make a model more effective at extracting information from long documents for harmful as well as helpful purposes.
Because the reread passages are copied verbatim into the model's decoding trajectory, they show which parts of the context an answer was based on, which can help users check the answer.
All benchmarks we use are publicly released for research and consist of Wikipedia passages and novels. We collect no new data and involve no human subjects or annotators.
As a training-free method, \ours{} needs no training compute. Our experiments took about 394 GPU-hours for the main reported runs (App.~\ref{app:impl}), and at inference \ours{} takes 1.67$\times$ the model time of direct answering, a cost that grows with the number of lookbacks.

\section*{Acknowledgements}
This research is based upon work supported by DARPA MAGICS Program No. HR0011263E079, DARPA ITM Program No. FA8650-23-C-7316, the Office of the Director of National Intelligence (ODNI), Intelligence Advanced Research Projects Activity (IARPA), via 560000C260018, the AI Research Institutes program by National Science Foundation and the Institute of Education Sciences, U.S. Department of Education through Award 2229873 - AI Institute for Transforming Education for Children with Speech and Language Processing Challenges, NSF Molecule Maker Lab Institute, an AI Institute for Molecular Discovery, Synthesis Strategy, and Manufacturing funded by the U.S. National Science Foundation under Awards No. 2019897 and 2505932, and NSF NAIRR award, CapitalOne-Illinois Center for Generative AI Safety, Knowledge Systems, and Cybersecurity (ASKS), Amazon-Illinois Center on AI for Interactive Conversational Experiences (AICE).

\bibliography{custom}

\clearpage

\appendix

\newenvironment{appprompt}{\list{}{\setlength{\leftmargin}{0.8em}\setlength{\rightmargin}{0pt}\setlength{\topsep}{3pt}\setlength{\partopsep}{0pt}}\item\relax\scriptsize\ttfamily\raggedright}{\endlist}

\section{Dataset Details}\label{app:benchmarks}

Table~\ref{tab:app-setup-bench} summarizes the evaluation sets.
Token counts are Qwen3 prompt tokens including the chat template and are identical for all methods. Spans are the units from which \ours{} selects its reads (App.~\ref{app:impl}).

\begin{table}[!hb]
\centering
\scriptsize
\setlength{\tabcolsep}{2.4pt}
\begin{tabular}{@{}l r r c r l@{}}
\toprule
 & & \multicolumn{2}{c}{Prompt tokens (K)} & & \\
\cmidrule(lr){3-4}
Benchmark & $n$ & mean & range & Spans & Metric \\
\midrule
HotpotQA-128K & 198 & 123.7 & 97.7--130.0 & 1,006 & SubEM \\
2Wiki & 200 & 7.6 & 1.0--17.1 & 60 & F1${}\geq{}$0.5 acc. \\
InfBench-MC & 200 & 112.5 & 69.9--120.3 & 880 & letter acc. \\
CLIPPER & 200 & 84.0 & 76.5--97.3 & 657 & paired acc. \\
NovelHopQA & 200 & 118.1 & 114.8--118.3 & 923 & SubEM \\
SagaScale & 91 & 95.8 & 67.9--118.1 & 749 & SubEM \\
\midrule
HotpotQA-8K & 300 & 7.1 & 4.8--8.5 & 55 & SubEM \\
HotpotQA-16K & 300 & 14.0 & 9.5--16.6 & 110 & SubEM \\
HotpotQA-32K & 300 & 28.5 & 18.4--33.7 & 225 & SubEM \\
HotpotQA-64K & 300 & 56.4 & 40.0--66.7 & 445 & SubEM \\
\bottomrule
\end{tabular}
\caption{Evaluation sets: the six main benchmarks and HotpotQA at shorter lengths (\S\ref{sec:length}; the 128K point is HotpotQA-128K). $n$: items (claim pairs on CLIPPER); Spans: mean number of candidate spans per item.}
\label{tab:app-setup-bench}
\end{table}

\paragraph{2Wiki.}
We use all 200 items of the \texttt{2wikimqa} task of LongBench \citep{bai-etal-2024-longbench}, built from 2WikiMultihopQA \citep{ho-etal-2020-constructing}, with LongBench's zero-shot prompt.
The prompts (at most 17,062 tokens) fit the native window of Qwen3-8B, which we use without YaRN. LongBench provides no gold passages.

\paragraph{HotpotQA-128K.}
HELMET's KILT file with 1,000 passages per context \citep{yen2025helmet,petroni-etal-2021-kilt,yang-etal-2018-hotpotqa} contains each question in three copies with the gold passages at different depths, and we keep the first copy.
We use questions 0--299 whose prompts have at most 130,100 tokens ($n{=}198$).
Each prompt has two demonstrations, chosen by a hash of the question, from HELMET's HotpotQA training file.
HotpotQA items have two gold passages (three on five items of HotpotQA-128K), and the contexts contain a verbatim duplicate of most of them (298 of the 401 in our 198 items). Only the first copy is labelled as gold, so label-based gold rates (\S\ref{sec:llama}, App.~\ref{app:res-cue}) are lower bounds: of \ours{}'s 792 picks, 200 are labelled gold and another 176 are copies of a gold passage.

\paragraph{CLIPPER.}
We sample 200 true/false claim pairs (seed 0) from CLIPPER's test split \citep{pham2025clipper}, restricted to books whose length field is 85,853--108,545 so that prompts stay under 128K tokens (400 claims about 20 books, the size of DySCO's unreleased sample).
A claim is correct if the TRUE/FALSE in its \texttt{<answer>} tag, or else the only one of ``true''/``false'' in the output, matches its label, and a pair counts only if both claims are correct.
Gold evidence is the set of chapters cited in CLIPPER's reasoning field.

\paragraph{InfBench-MC.}
We re-implement DySCO's loader for the English multiple-choice task of InfiniteBench \citep{zhang-etal-2024-bench}: the first 200 items of a seed-42 permutation of the 229 items, with two demonstrations whose stories are replaced by ``[story text]''.
DySCO's truncation to 130,862 Llama-2 tokens overflows the 128K window under Qwen3's tokenizer, so we keep the first 120,000 Qwen3 tokens of each story.
Scoring follows DySCO: the output (or its \texttt{Answer:} line) must equal the gold letter or ``letter.\ option'', or contain ``letter.\ option''.

\paragraph{NovelHopQA.}
From the one- and two-hop questions of NovelHopQA \citep{gupta-etal-2025-novelhopqa}, we keep those with answers of at most five words, no boilerplate or references to ``the passage'', gold paragraphs found verbatim within a 118,000-token window, and a unique question, and take the first 100 of each hop count by a hash of the item id.
Each context is a window of about 118,000 tokens of the novel (114,736 to 118,199) that contains the gold paragraphs, with a start drawn by the same hash and both ends snapped to paragraph boundaries.

\paragraph{SagaScale.}
We use the English questions of SagaScale \citep{du2025sagascale} whose whole novel has at most 120,000 tokens without Project Gutenberg boilerplate (91 questions about 14 novels).
The gold string occurs in the novel for only 54 of the 91 items under SubEM's normalization, which caps SubEM. The benchmark's authors grade with an LLM judge, and App.~\ref{app:judge} reports one.

\paragraph{HotpotQA at shorter lengths.}
For \S\ref{sec:length} we use HELMET's HotpotQA KILT files with 50, 105, 220 and 440 passages per context and questions 0--299 ($n{=}300$ at every length).
All lengths use the YaRN checkpoint so that only the context length varies, so the 8K point is not directly comparable with 2Wiki.

\paragraph{2Wiki at longer lengths.}
For \S\ref{sec:length} we pad each of the 200 2Wiki contexts with distractor passages drawn from other 2Wiki items (seed 0, no passage repeated), keep all of the item's own passages, shuffle the passages, and fill to 8K, 16K, 32K, 64K and 128K Qwen3 tokens. Here 69 items exceed 8K and 7 exceed 16K with their own passages alone and are kept at their own length.

\paragraph{Development and ablation sets.}
Hyperparameters were set on two HotpotQA development splits (App.~\ref{app:impl}): split A has questions 288--387 at 64K ($n{=}100$), and split B has the questions among 488--637 whose prompts fit at 128K ($n{=}100$). Split A shares questions 288--299 with the length analysis at 64K, and 9 of them with HotpotQA-128K.
The read ablation of Table~\ref{tab:kill} uses questions 0--287 at 64K ($n{=}288$) and those of the first 288 questions whose prompts fit at 128K ($n{=}189$).

\section{Implementation Details}\label{app:impl}

\ours{} uses the 16 query-focused retrieval heads \citep[QRHead;][]{zhang-etal-2025-query-focused} released with DySCO for each model, used as released without re-selecting them for our cue or our benchmarks, and reads the context in two rounds, pasting the two highest-ranked unread passages in each. All hyperparameters of \ours{} were set with Qwen3-8B on development questions, from HotpotQA and, for the block size, from CLIPPER, and are shared by all benchmarks and models. The only exception is the ratio of the adaptive stop on CLIPPER, which the main experiments do not use (App.~\ref{app:res-rounds}).
We test differences with a paired bootstrap \citep{koehn-2004-statistical,dror-etal-2018-hitchhikers}, and App.~\ref{app:prereg} describes the evaluation protocol.

\subsection{Retrieval Heads, Spans and Reads}

\paragraph{Head sets.}
We use the QRHead lists in DySCO's released configuration files unchanged. They also drive the DySCO baseline.
For Qwen3-8B these are 16 of its 1,152 query heads, as (layer, head): (17,4), (18,5), (19,13), (19,14), (19,28), (20,14), (20,15), (20,16), (21,8), (21,10), (21,11), (21,17), (21,18), (21,31), (22,4), (24,13).
Qwen3-4B's list has 16 heads in layers 18--24, and Llama-3.1-8B's has 16 heads in layers 13--19.

\paragraph{Spans.}
On HotpotQA each \texttt{Document (Title: \ldots)} block is one span, and blocks longer than 256 tokens are cut into pieces of about 128 tokens. Other contexts are tiled into blocks of about 128 tokens.

\paragraph{Reading the cue.}
On each step whose attention is read, a probe forward pass with eager attention runs layers 0--24 without writing the KV cache before the ordinary forward pass. The post-softmax attention rows of the heads are averaged and accumulated in DySCO's exponential moving average (decay 0.75, bfloat16), which is reset at each reasoning prompt.
The cue of a round is the mean of the last 8 moving-average rows of its statement, summed over each span's tokens (including pasted copies of the span), with excluded spans set to zero and the rest renormalized.
If less than 10\% of the cue mass falls on the document, the round would fall back to the template cue, which never happened (the share was at least .194 in every round).
The two highest-scoring spans not yet pasted are pasted in document order as raw token slices under the evidence header, in one forward pass without attention reading.
Spans are deduplicated by position rather than by text, so both copies of a duplicated passage can be pasted (in 101 of the 396 \ours{} reads on HotpotQA-128K).

\subsection{Decoding and Hyperparameters}\label{app:decoding}

\paragraph{Token caps and stopping.}
The maximum number of new tokens for the whole output of Vanilla, DySCO and UniAttnS, and for the answer of the other methods, is 20 and 20 on HotpotQA at every length (HELMET's setting), 288 and 48 on 2Wiki, 768 and 512 on CLIPPER, 96 and 64 on InfBench-MC, and 32 and 32 on NovelHopQA and SagaScale; Vanilla reaches its cap on 12.1\% of HotpotQA-128K items.
Statements have at most 24 tokens, with end-of-sequence suppressed, and stop at the first newline after at least 4 tokens (the statement usually opens with a newline).
The answers of the methods with reads stop at the first newline after at least 2 tokens, and those of the self-quoted control have no newline stop.

\paragraph{Hyperparameters.}
Table~\ref{tab:app-setup-constants} lists \ours{}'s hyperparameters.
On development split A (App.~\ref{app:benchmarks}), the number of cue rows and the fallback threshold were chosen among three settings (1 or 8 rows; threshold 0.05 or 0.10) by round-2 gold recall: 8 rows gave .218 against .210 for the other two, and SubEM 51.0 against 48.0, a small margin on 100 items.
On the same items, the initially planned answer prompt \texttt{Final answer:} (with which split A itself was decoded) produced sentence answers that reached the cap on 45--51\% of items, so every method with an answer prompt uses \texttt{Answer:}, as the task prompts request.

\begin{table}[t]
\centering
\footnotesize
\setlength{\tabcolsep}{3pt}
\begin{tabular}{@{}p{2.8cm} p{2.0cm} p{2.4cm}@{}}
\toprule
Hyperparameter & Value & Source \\
\midrule
\raggedright Head set & \raggedright QRHeads & \raggedright DySCO release \tabularnewline
\raggedright Moving-average decay; warm-up & \raggedright 0.75; 8 steps & \raggedright DySCO configuration \tabularnewline
\raggedright Template-cue window & \raggedright last 8 prompt tokens & \raggedright ReContext \tabularnewline
\raggedright Statement & \raggedright ${\leq}$24 tokens & \raggedright design \tabularnewline
\raggedright Rounds; spans per read & \raggedright 2; 2 & \raggedright design (App.~\ref{app:prereg}) \tabularnewline
\raggedright Span unit & \raggedright ${\approx}$128 tokens & \raggedright design \tabularnewline
\raggedright Cue rows & \raggedright 8 & \raggedright dev split A \tabularnewline
\raggedright Fallback threshold & \raggedright 0.10 & \raggedright dev split A \tabularnewline
\raggedright Answer prompt & \raggedright \texttt{Answer:} & \raggedright dev split A \tabularnewline
\raggedright Prompt length limit & \raggedright 130,100 tokens & \raggedright read ablation \tabularnewline
\raggedright Adaptive stop ($\rho$, $\tau$) & \raggedright 0.3 (CLIPPER 0.03), 0.03 & \raggedright dev split A, CLIPPER dev; not used \tabularnewline
\bottomrule
\end{tabular}
\caption{Hyperparameters of \ours{}. The adaptive stop is not used: every \ours{} item runs two rounds (App.~\ref{app:res-rounds}).}
\label{tab:app-setup-constants}
\end{table}

\subsection{Compute and Reproducibility}

\paragraph{Hardware and software.}
Experiments ran one item at a time on single NVIDIA H100, A100 or GH200 GPUs with PyTorch, transformers 4.57.3, FlashAttention 2.8.3 and bfloat16 weights.
Prefill and unsteered decoding use FlashAttention-2, and every probed or steered step uses eager attention.
At 128K, Qwen3-8B peaks at 45.7\,GB of allocated GPU memory, and each method runs its own prefill (23.8 of Vanilla's 24.9\,s per item on an H100 NVL).
These experiments and development split B took about 394 GPU-hours (241 for the main benchmarks), not counting model loading, the other models and benchmarks and the experiments reported only in App.~\ref{app:analyses}.

\paragraph{Generation configuration.}
Qwen3's generation configuration enables sampling, and transformers~4.57 then adds temperature, top-$k$ and top-$p$ processors even to greedy decoding. Our decoder disables them and applies its own processors per segment.
Greedy runs from before this fix (development split A, the read ablations and most runs of App.~\ref{app:analyses} outside the main and narrative QA runs) are unaffected except at a step where every token is masked, which occurred in 1 of 20,754 \ours{} statements. After the fix, the 64K run of the length analysis reproduces the Vanilla outputs of the 64K read ablation byte for byte on their 288 shared items.

\section{Baseline Details}\label{app:baselines}

Each baseline runs with its released code and settings: UniAttnS and DySCO with DySCO's released implementation, ReContext with its released code and per-dataset settings, and A-MEM with its released memory code over 1,024-token chunks of the context. All baselines run on the same questions as \ours{}, with greedy decoding and thinking disabled, and all except ReContext share the prompts, answer prompt and token caps of \ours{}.
DySCO keeps its released head sets, moving average and selection rule (top-$p$ 0.975, $K{=}4096$, $\beta{=}2.0$). With Qwen3-8B we use its 128K setting ($K{=}8192$, $\beta{=}2.5$) on HotpotQA-128K, NovelHopQA and SagaScale, where it scores higher on HotpotQA-128K (44.9 vs.\ 42.9), and for the other models the released setting for their context range.
UniAttnS applies one attention temperature in every attention call, including the prefill, with DySCO's values ($\tau{=}0.975$ for Qwen3-8B, 0.95 for Qwen3-4B and 0.9 for Llama-3.1-8B).
ReContext runs unchanged and is scored with its released evaluation code. A-MEM builds its notes with its released prompts, using the evaluated model, and answers from the 8 notes it retrieves for the question and the notes linked to them.

The ablation controls run with Qwen3-8B only. Template replay rereads, in two lookbacks of two passages, the passages ranked highest by the attention of the last 8 prompt tokens, which is how ReContext selects context, and the One-round read stops after \ours{}'s first lookback, like Attrieval's single reread of the context that the attention of the model's reasoning selects. Both only approximate these systems, and their numbers should not be attributed to either. The self-quoted control of Table~\ref{tab:ablation} writes three quotes of at most 80 tokens, each asking for a different passage, and then answers.

\section{Evaluation Protocol}\label{app:prereg}

\paragraph{Metrics.}
SubEM, strict EM and token-F1 follow HELMET's implementation, applied to the rest of the first \texttt{Answer:} line of the output, or else to its first line, normalized and maximized over gold answers.
On 2Wiki, an item is correct if its first output line has LongBench token-F1 of at least 0.5 against a gold answer. CLIPPER uses paired accuracy over 200 pairs (chance 25\%), with per-claim accuracy as its strict EM, and InfBench-MC uses DySCO's letter rule (chance 25\%).

\paragraph{Significance testing.}
We compare methods on the same items with a paired bootstrap over items (over claim pairs on CLIPPER) with 20,000 resamples, and report differences in points with 95\% percentile intervals and two-sided $p$ (twice the smaller share of resampled differences at or below and at or above zero).
In the appendix tables, a difference is marked as significant if it is at least 3 points and $p<.05$.
We apply no multiplicity correction. With Qwen3-8B, all five significant differences of \ours{} from Vanilla on the primary metrics of Table~\ref{tab:main} remain significant under a Holm correction over the six benchmarks.

\section{Additional Results}\label{app:results}

\subsection{Strict EM and Token-F1}\label{app:metrics}

SubEM credits an answer that contains the gold string.
Under strict exact match, \ours{}'s gains with Qwen3-8B persist on 2Wiki (+30.0), HotpotQA-128K (+8.1), CLIPPER (+9.0 per claim) and SagaScale (+15.4).
After reading, \ours{} more often answers in a full sentence: 37 of its 198 HotpotQA-128K answers contain the gold string without matching it exactly, against 26 for Vanilla.

Table~\ref{tab:app-metrics-summary} gives \ours{}'s difference from Vanilla under all three metrics.

\begin{table*}[!tp]
\centering
\scriptsize
\setlength{\tabcolsep}{3pt}
\begin{tabular}{@{}l l l l@{}}
\toprule
Benchmark & Primary metric & Strict EM & Token-F1 \\
\midrule
2Wiki & $+35.00$ [$+27.50$, $+42.50$], $p<.001$\up & $+30.00$ [$+22.50$, $+37.50$], $p<.001$\up$^a$ & $+33.09$ [$+26.06$, $+40.13$], $p<.001$\up \\
HotpotQA-128K & $+13.64$ [$+7.58$, $+19.70$], $p<.001$\up & $+8.08$ [$+2.02$, $+14.14$], $p{=}.012$\up & $+9.87$ [$+4.18$, $+15.59$], $p{=}.001$\up \\
CLIPPER & $+17.50$ [$+10.00$, $+25.00$], $p<.001$\up$^b$ & $+9.00$ [$+4.50$, $+13.50$], $p<.001$\up$^c$ & \na \\
InfBench-MC & $+3.00$ [$-2.50$, $+8.50$], $p{=}.321$ & $+3.00$ [$-2.50$, $+8.50$], $p{=}.321$ & \na \\
\midrule
SagaScale & $+18.68$ [$+9.89$, $+27.47$], $p<.001$\up & $+15.38$ [$+7.69$, $+23.08$], $p<.001$\up & $+19.60$ [$+11.23$, $+28.37$], $p<.001$\up \\
\bottomrule
\end{tabular}
\caption{\ours{}$-$Vanilla under the three metrics (Qwen3-8B; \ours{} as in Table~\ref{tab:main}, joined by item with the Vanilla of the main run, or of its own run on SagaScale), with 95\% intervals and $p$.
\up: at least 3 points above Vanilla and $p<.05$.
$^a$Not among our pre-specified metrics on 2Wiki.
$^b$Paired accuracy over 200 pairs.
$^c$Per-claim accuracy over 400 claims.}
\label{tab:app-metrics-summary}
\end{table*}

\ours{}'s gain over Vanilla holds under every available metric on 2Wiki, HotpotQA-128K, CLIPPER and SagaScale.

\subsection{LLM Judge}\label{app:judge}
String metrics can penalize a correct answer that is phrased differently from the gold answer, and can credit a long answer that merely contains it.
We therefore re-score every free-text answer with an LLM judge that sees the question, the gold answer and the model's answer and decides whether the answer is correct, regardless of its length.
The judge is Mistral-Nemo-Instruct-2407, from a model family that we do not evaluate, with greedy decoding. A second judge, Qwen3-8B, disagrees with it on at most 7.8\% of the answers.
Table~\ref{tab:app-judge} shows that \ours{}'s gains hold under the judge on all four free-text benchmarks with both Qwen3 models, while UniAttnS and DySCO stay within 4 points of Vanilla.

\begin{table}[t]
\centering
\footnotesize
\setlength{\tabcolsep}{2.5pt}
\begin{tabular}{@{}llcccc@{}}
\toprule
 & & \begin{tabular}[b]{@{}c@{}}Hotpot\\128K\end{tabular} & 2Wiki & \begin{tabular}[b]{@{}c@{}}Novel-\\HopQA\end{tabular} & \begin{tabular}[b]{@{}c@{}}Saga-\\Scale\end{tabular} \\
\midrule
\multirow{4}{*}{\rotatebox{90}{\scriptsize Qwen3-4B}}
 & Vanilla  & 34.8 & 43.0 & 21.0 & 11.0 \\
 & UniAttnS & 32.8 & 44.0 & 23.0 & 7.7 \\
 & DySCO    & 37.9 & 45.0 & 20.5 & 12.1 \\
 & \ours{}  & \best{59.1}\up & \best{70.5}\up & \best{32.0}\up & \best{20.9}\up \\
\midrule
\multirow{4}{*}{\rotatebox{90}{\scriptsize Qwen3-8B}}
 & Vanilla  & 50.0 & 42.0 & 27.5 & 9.9 \\
 & UniAttnS & 51.5 & 40.5 & 28.0 & 9.9 \\
 & DySCO    & 54.0 & 41.5 & 31.5 & 8.8 \\
 & \ours{}  & \best{64.6}\up & \best{79.0}\up & \best{40.0}\up & \best{35.2}\up \\
\bottomrule
\end{tabular}
\caption{Accuracy under the LLM judge (\%). \up: \ours{} at least 3 points above Vanilla with $p<0.05$ (paired bootstrap).}
\label{tab:app-judge}
\end{table}

\subsection{Per-Question Cost}\label{app:cost}
All timings use one exclusive GH200 GPU per method and one question at a time.
On HotpotQA-128K (\S\ref{sec:cost}), \ours{} spends 42.9 seconds per question in the model, against 25.8 for Vanilla, 24.7 for UniAttnS, 36.6 for DySCO, 93.6 for ReContext and 383.4 for A-MEM, so it takes 1.67$\times$ the model time of Vanilla (95\% CI 1.48--1.87).
End to end, \ours{} takes 66.6 seconds per question, Vanilla 51.5, ReContext 94.5 and A-MEM 386.7. Every method run in our pipeline spends 23.7 to 27.2 seconds per question outside the model, and ReContext's harness and A-MEM less than 4 seconds.
On SagaScale (46 questions, the same setting), \ours{} takes 1.46$\times$ the wall-clock time of Vanilla, which takes 40.9 seconds per question (95\% CI of the ratio 1.07--2.07), against 1.08$\times$ for UniAttnS and 0.90$\times$ for DySCO, whose intervals are equally wide.
\ours{}'s peak GPU memory is within 10 MiB of Vanilla's on both benchmarks.

\subsection{Generalization to Gemma 4}\label{app:gemma}
To test \ours{} on another model family, we run it with Gemma 4 12B (\texttt{gemma-4-12B-it}) on 2Wiki and HotpotQA-128K.
Gemma 4 differs from the Qwen3 and Llama models in its attention: 40 of its 48 layers attend only within a sliding window of 1,024 tokens, and only the other 8 attend over the whole context.
No QRHead set has been released for this model, so we select its 16 retrieval heads ourselves, independently of any benchmark: we decode six synthetic multi-needle inputs of 8K tokens and keep the 16 heads with the largest attention mass on the needles.
All 16 lie in four of the full-attention layers, as heads in the sliding-window layers cannot attend to distant passages.
\ours{} improves over Vanilla by 11.0 points on 2Wiki ($p<0.001$) and by 11.3 points on HotpotQA-128K ($p=0.001$; Table~\ref{tab:app-gemma}).

\begin{table}[t]
\centering
\footnotesize
\begin{tabular}{@{}lcc@{}}
\toprule
 & 2Wiki & HotpotQA-128K \\
\midrule
Vanilla      & 67.5 & 52.1 \\
\ours{}      & \best{78.5} & \best{63.4} \\
\bottomrule
\end{tabular}
\caption{Gemma 4 12B with heads selected by our task-independent procedure (metrics as in Table~\ref{tab:main}).}
\label{tab:app-gemma}
\end{table}

\section{Additional Analyses}\label{app:analyses}

\subsection{Cue Precision}\label{app:res-cue}

Table~\ref{tab:app-cue} counts how often each cue selects a gold passage on HotpotQA-128K (main run) and a gold paragraph on NovelHopQA, the two benchmarks whose gold evidence is labelled at the passage level. Chance is about 0.2\% of picks at 128K (two picks among about 1,006 spans).
On HotpotQA-128K the template cue almost never selects gold (0.4\%), BM25 over the statement selects gold on 15.2\% of picks and attention of the statement on 25.3\%. On NovelHopQA, BM25 over the statement is slightly more precise than attention (22.4\% vs 20.1\%).
The One-round read is more precise than \ours{} on both benchmarks because \ours{}'s second-round picks are less often gold.

\begin{table}[!tp]
\centering
\scriptsize
\setlength{\tabcolsep}{3pt}
\begin{tabular}{@{}l rrr rr@{}}
\toprule
 & \multicolumn{3}{c}{HotpotQA-128K} & \multicolumn{2}{c}{NovelHopQA} \\
\cmidrule(lr){2-4}\cmidrule(l){5-6}
Cue & Gold & $+$copies & Items & Gold & Items \\
\midrule
Template cue & 0.4 & 3 & 1.5 & 3.2 & 13.0 \\
BM25, question & 14.9 & 112 & 55.6 & 20.9 & 72.0 \\
BM25, statement & 15.2 & 114 & 50.0 & 22.4 & 76.0 \\
Attention, round 1 only & 29.3 & 113 & 57.1 & 31.0 & 56.5 \\
Attention (\ours{}) & 25.3 & 176 & 72.2 & 20.1 & 68.0 \\
\quad round 1 / round 2 & 29.3 / 21.2 & & & 31.0 / 9.2 & \\
\bottomrule
\end{tabular}
\caption{Cue precision: \% of picks that are labelled gold (of 792 picks, 396 for one round, on HotpotQA-128K; 800 and 400 on NovelHopQA) and \% of items with at least one gold pick. Rows: Template replay, BM25 replay, BM25-cued read, One-round read and \ours{}. $+$copies: further picks that are verbatim copies of a gold passage.}
\label{tab:app-cue}
\end{table}

\paragraph{Duplicated gold passages.}
In the HELMET HotpotQA files the text of a gold passage often occurs twice among an item's documents (298 of the 401 gold passages of our 198 items at 128K, 74\% of them; 62--71\% at 8K--64K), and only the first occurrence is labelled.
Counting verbatim copies as gold raises \ours{}'s precision from 25.3\% to 47.5\% and leaves the ordering of the cues unchanged, although BM25 over the question (29.0\%) and over the statement (29.5\%) then almost tie. All gold rates and recall values on HotpotQA in this paper are therefore lower bounds.

\subsection{Context Length}\label{app:res-length}

On the HotpotQA length series (\S\ref{sec:length}), \ours{}'s round-1 recall of gold passages stays between 29.0\% and 35.1\% from 8K to 128K, so at 8K the cue finds gold about as often as at 64K, yet the accuracy gain there is only $+5.67$ points.
Under strict EM, \ours{}$-$Vanilla is $+10.3$ at 32K ($p{<}.001$), $+13.0$ at 64K ($p{<}.001$) and $+8.1$ at 128K ($p{=}.012$).
In an exploratory bootstrap over the 300 shared questions, \ours{}'s gain at 32--64K exceeds that at 8--16K by $+9.2$ [$+5.3$, $+13.0$] points.

\subsection{Computing the Cue Without Pasting}\label{app:res-nopaste}

\begin{table}[t]
\centering
\footnotesize
\setlength{\tabcolsep}{3.5pt}
\begin{tabular}{@{}lcccc@{}}
\toprule
 & \multicolumn{2}{c}{Accuracy} & \multicolumn{2}{c}{Gold recall} \\
\cmidrule(lr){2-3}\cmidrule(l){4-5}
Method & SubEM & EM & R1 & R2 \\
\midrule
\multicolumn{5}{@{}l}{\textit{HotpotQA, 64K}}\\
Vanilla                          & 43.1 & 31.9 & \na & \na \\
\quad + answer prompt only       & 43.1 & 33.3 & \na & \na \\
Template replay                  & 37.2 & 28.1 & 0.5 & 0.2 \\
Question-cue replay              & 45.8 & 34.7 & 20.9 & 9.5 \\
\ours{}, template picks     & 38.9 & 33.0 & 0.5 & 0.2 \\
\ours{}, random picks            & 38.5 & 31.9 & 0.7 & 0.8 \\
\ours{}                           & \best{59.0} & \best{45.8} & \best{32.5} & \best{22.6} \\
\midrule
\multicolumn{5}{@{}l}{\textit{HotpotQA, 128K}}\\
Vanilla                          & 42.9 & 29.6 & \na & \na \\
\quad + answer prompt only       & 43.4 & 30.2 & \na & \na \\
Template replay                  & 39.7 & 21.2 & 0.8 & 0.0 \\
Question-cue replay              & 46.6 & 27.0 & 12.3 & 7.0 \\
\ours{}, template picks     & 41.3 & 20.1 & 0.8 & 0.0 \\
\ours{}, random picks            & 37.6 & 19.0 & 0.8 & 0.3 \\
\ours{}                           & \best{56.6} & \best{38.1} & \best{29.5} & \best{20.4} \\
\bottomrule
\end{tabular}
\caption{Ablation of the read on HotpotQA (Qwen3-8B; 288 questions at 64K, 189 at 128K; Vanilla and \ours{} as in Table~\ref{tab:main} and Figure~\ref{fig:length}). With the statements kept but template-cue or random spans pasted, the gain disappears, and the statement's cue retrieves far more gold passages. R1/R2: share of gold passages retrieved in round 1/2 (\%). EM: strict exact match.}
\label{tab:kill}
\end{table}

A control that writes \ours{}'s statements and computes its cue in both rounds but pastes nothing does not differ significantly from Vanilla, $+2.0$ ($p{=}.42$) at 64K (200 questions of the read ablation) and $-2.1$ ($p{=}.37$) at 128K (its 189 questions), and \ours{} is $+17.0$ and $+15.9$ points above it ($p<.001$).
Without the first paste, the model also writes a different second statement, identical to \ours{}'s on only 48 of 200 and 47 of 189 items, so the control removes both the pasted text and its effect on the second cue.

\subsection{Number of Rounds}\label{app:res-rounds}

\paragraph{Adaptive stopping and answer selection.}
We also run \ours{} with the adaptive stop of \S\ref{sec:method} and at most three lookbacks: before round $r\geq2$, it stops when the new cue's largest mass on an unread span is below 0.3 times its mass on the spans already pasted, or below 0.03.
On CLIPPER, the ratio is 0.03 instead of 0.3, chosen on 97 claim pairs from CLIPPER's development split (whose books are not in the test set), and the statement written before a stop is removed before the model answers.
Table~\ref{tab:app-adaptive} compares it with two fixed rounds on the full test sets with Qwen3-8B.
The adaptive stop stays within 2.5 points of two fixed rounds on every benchmark.
The rule stops when the new statement points mainly to passages already reread, that is, when the model has nothing new to look for, and it does so after the first lookback on 69\% to 97\% of the questions (32\% on CLIPPER).
The adaptive stop thus trades a small loss of accuracy for fewer lookbacks, and two fixed lookbacks remain more accurate on three of the five benchmarks.

\begin{table}[!tp]
\centering
\footnotesize
\setlength{\tabcolsep}{4pt}
\begin{tabular}{@{}lccc@{}}
\toprule
 & \multicolumn{2}{c}{Accuracy} & \\
\cmidrule(lr){2-3}
Benchmark & Two rounds & Adaptive & Rounds \\
\midrule
HotpotQA-128K & 56.1 & 54.0 & 1.31 \\
InfBench-MC   & 68.0 & 66.0 & 1.03 \\
CLIPPER       & 57.5 & 58.0 & 1.90 \\
NovelHopQA    & 34.5 & 36.0 & 1.13 \\
SagaScale     & 25.3 & 24.2 & 1.11 \\
\bottomrule
\end{tabular}
\caption{Adaptive stopping against two fixed rounds (Qwen3-8B, full test sets, two rounds as in Table~\ref{tab:main}). Rounds: mean number of lookbacks with the adaptive stop.}
\label{tab:app-adaptive}
\end{table}

Choosing per item between \ours{} and Vanilla by the answer's mean log-probability is significantly below always answering with \ours{} on 2Wiki ($-22.50$, $p<.001$) and CLIPPER ($-15.00$ pairs, $p<.001$), and choosing between \ours{} and the One-round read helps only on NovelHopQA ($+4.00$, $p{=}.019$).

\subsection{Answer Length at 128K}\label{app:res-pastetax}

On HotpotQA-128K, \ours{}'s answers are often longer than Vanilla's: 26 of 198 run to the 20-token cap (12 of them wrong), and 37 are correct under SubEM but not under strict EM, against 26 for Vanilla.
A digest line after the last read (at most 16 tokens, opened by ``What this tells us:'') reduces this cost: in the 128K no-paste control run, \ours{}+digest $-$ \ours{} is $+1.06$ SubEM ($p{=}.74$) but $+4.76$ strict EM ($p{=}.045$).

\section{Discussion}\label{app:discussion}

\paragraph{Which models benefit.}
\ours{} asks two things of a model: its statement has to name the evidence it still needs, and its retrieval heads have to follow that statement to the passages that contain it.
The cue comparison of Table~\ref{tab:cue} tests both at once, and it tracks where \ours{} helps. The statements of the Qwen3 models find the evidence about twice as often as their questions, and the gains are large. Llama-3.1-8B's statement finds it less often than its question, and the gain is small.
Gemma 4, a third family whose attention is mostly restricted to a sliding window, benefits on both a short (2Wiki) and a long (HotpotQA-128K) benchmark once its heads are chosen by a task-independent procedure (App.~\ref{app:gemma}).
The dependence on the model is therefore a property of the mechanism rather than of one model family. A method that rereads where the model's attention points can only be as good as that attention.
This also makes the dependence easy to check. Comparing the two cues on a few questions with labelled evidence needs no change to the model and no tuning, and it indicates whether \ours{} will help before it is used. For models whose heads do not follow their own statements, training the model to state its need in a form its heads can follow (Limitations) is the natural extension.

\paragraph{Attention and external retrievers.}
The retriever rows of Table~\ref{tab:ablation} use the same statements, the same two rounds and the same number of passages per round as \ours{}, and only replace the attention cue with BM25 or an embedding model. They are thus iterative retrievers driven by \ours{}'s statement of what is missing, close to methods that query a retriever with intermediate reasoning.
Two things follow from them. First, the statement is a better query than the question for both retrievers on HotpotQA-128K and CLIPPER, so much of the gain comes from what is asked for rather than from the scorer. Second, the attention cue scores the passages from the KV cache that the model already builds to answer, so it needs no index, no second model and no separate encoding of the context.
We therefore see the scorer as a choice that is orthogonal to the cue. Where an external retriever matches the statement better, as the embedding model does on CLIPPER, it can replace attention within \ours{} without changing the rest of the method.

\paragraph{Cost and deployment.}
\ours{} needs the attention weights of a few heads, so it applies to open-weight models run on one's own inference stack and not to models served only through an API.
The added computation comes from the statement tokens, the partial forward passes that read attention while they are written, and the prefill of the reread passages. The long context is prefilled only once.
The number of lookbacks sets the trade-off between accuracy and time. One lookback brings most of the gain on four of the five benchmarks of Table~\ref{tab:rounds}, and stopping adaptively performs 1.0 to 1.9 lookbacks on average while staying within 2.5 points of two fixed lookbacks (App.~\ref{app:res-rounds}).
For a model without released retrieval heads, the selection procedure of App.~\ref{app:gemma} decodes six synthetic inputs of 8K tokens once per model, which is small next to the cost of answering a single 128K-token question.

\paragraph{Choice of retrieval heads.}
We use the head sets released with DySCO unchanged, selected before and independently of our cue and our benchmarks, so the results do not rely on choosing heads for \ours{}.
For Gemma 4, where no set was released, a simple needle-based selection was enough. The cue averages the attention of 16 heads, which makes it less dependent on any single head.
Choosing heads by how well the statement's attention finds the evidence on development data could strengthen \ours{} further, especially for models such as Llama-3.1-8B, and we leave this to future work.

\paragraph{When \ours{} hurts.}
A lookback can fail in three ways: the statement asks for the wrong information, the heads do not lead to the passage that holds it, or the model reads the passage but does not use it.
The first two can be seen in the cue precision of App.~\ref{app:res-cue}, and both add text that does not contain the evidence close to where the model answers. This is the likely reason why accuracy can drop when the cue is weak, as with Llama-3.1-8B, and why further rounds lower accuracy on NovelHopQA, where later reads rarely land on a gold paragraph (\S\ref{sec:rounds}).
Stopping when a new statement points mainly to passages that were already reread (App.~\ref{app:res-rounds}) limits the cost of such reads, and a stronger cue reduces how often they happen.

\end{document}